\documentclass{article}

\usepackage[dblblindworkshop, final]{neurips_2026}
\workshoptitle{Interpretability for Discovery}

\usepackage[utf8]{inputenc}
\usepackage[T1]{fontenc}
\usepackage{hyperref}
\usepackage{url}
\usepackage{booktabs}
\usepackage{amsfonts}
\usepackage{amsmath}
\usepackage{microtype}
\usepackage{xcolor}
\usepackage{graphicx}

\makeatletter
\renewcommand{\section}{%
  \@startsection{section}{1}{\z@}%
                {-2.0ex \@plus -0.5ex \@minus -0.2ex}%
                { 0.2ex \@plus  0.1ex \@minus  0.1ex}%
                {\large\bf\raggedright}%
}
\renewcommand{\subsection}{%
  \@startsection{subsection}{2}{\z@}%
                {-1.8ex \@plus -0.5ex \@minus -0.2ex}%
                { 0.2ex \@plus  0.1ex}%
                {\normalsize\bf\raggedright}%
}
\renewcommand{\subsubsection}{%
  \@startsection{subsubsection}{3}{\z@}%
                {-1.5ex \@plus -0.5ex \@minus -0.2ex}%
                { 0.2ex \@plus  0.1ex}%
                {\normalsize\bf\raggedright}%
}
\makeatother

\setcitestyle{numbers,square,comma}
\AtBeginDocument{\ifdefined\nolinenumbers\nolinenumbers\fi}  % guarded 2026-11-01: lineno absent under final
\makeatletter
\renewcommand{\section}{%
  \@startsection{section}{1}{\z@}%
                {-1.2ex \@plus -0.4ex \@minus -0.2ex}%
                { 0.2ex \@plus  0.1ex \@minus  0.1ex}%
                {\large\bf\raggedright}%
}
\renewcommand{\subsection}{%
  \@startsection{subsection}{2}{\z@}%
                {-1.0ex \@plus -0.3ex \@minus -0.2ex}%
                { 0.2ex \@plus  0.1ex}%
                {\normalsize\bf\raggedright}%
}
\renewcommand{\subsubsection}{%
  \@startsection{subsubsection}{3}{\z@}%
                {-0.9ex \@plus -0.3ex \@minus -0.2ex}%
                { 0.2ex \@plus  0.1ex}%
                {\normalsize\bf\raggedright}%
}
\makeatother
\AtBeginDocument{%
  \setlength{\abovedisplayskip}{3pt plus 1pt minus 1pt}%
  \setlength{\belowdisplayskip}{3pt plus 1pt minus 1pt}%
  \setlength{\abovedisplayshortskip}{1pt plus 1pt minus 1pt}%
  \setlength{\belowdisplayshortskip}{2pt plus 1pt minus 1pt}%
}

\title{SpatialCell-JEPA: do pathology foundation-model cell embeddings
already encode neighborhood context?}

\author{%
  \parbox{0.98\textwidth}{\centering{}Sunho Park\textsuperscript{1}, Max
Van Belkum\textsuperscript{2,3}, Minji Kim\textsuperscript{4}, Jean R.
Clemenceau\textsuperscript{1}, Seock-Jin Chung\textsuperscript{1}, Yoon
Ho Choi\textsuperscript{5}, Sung Hak Lee\textsuperscript{6}, Tae Hyun
Hwang\textsuperscript{1}}\\
  \parbox{0.98\textwidth}{\centering\small{}\textsuperscript{1}Section
of Surgical Research, Vanderbilt University Medical Center, Nashville,
TN, USA \\ \textsuperscript{2}Medical Scientist Training Program,
Vanderbilt University School of Medicine, Nashville, TN, USA \\
\textsuperscript{3}Department of Pathology, Microbiology and Immunology,
Vanderbilt University Medical Center, Nashville, TN, USA \\
\textsuperscript{4}Department of Biomedical Engineering, Vanderbilt
University, Nashville, TN, USA \\ \textsuperscript{5}Artificial
Intelligence Research Center, Hallym University Chuncheon Sacred Heart
Hospital, 77 Sakju-ro, Chuncheon 24253, Republic of Korea \\
\textsuperscript{6}Department of Hospital Pathology, Seoul St.~Mary's
Hospital, College of Medicine, The Catholic University of Korea, Seoul,
Republic of Korea}\\%
}

\begin{document}
\maketitle

\begin{abstract}
A cell in tissue is best understood in its spatial context: in a tumor
microenvironment, what a cell is doing depends not only on its own state
but also on which cells surround it. We set out to use that context to
improve cell typing in hematoxylin and eosin (H\&E) images. Borrowing
the prediction objective of joint-embedding predictive architectures
(JEPA), we train a predictor to estimate a cell's frozen
foundation-model embedding, together with a heteroscedastic noise term,
from its spatial neighbor cells, and evaluate on patient-held-out cell
typing across twelve Visium HD slides. It did not improve typing: the
neighbor-derived estimate types cells as well as the cell's own
embedding (macro-F1, the F1 score averaged over tumor, immune and
stromal cells: 0.619 against 0.616 with a logistic probe at a
\(56\,\mu\mathrm{m}\) crop); in all eight settings, four probe variants
at each of two crops (the bigger one with a separately configured
predictor), their difference stays within \(\pm 0.011\) at 90 percent
confidence, and a predictor trained on a second foundation model differs
by \(-0.0022\). Two measurements on the main foundation model point to
why. The predictor's attention is local: it uses about seven of its
thirty-six context cells, at a weighted mean distance inside the
half-width of the crop the embedding was computed from. A cell-only
embedding, computed from the same crop with the encoder allowed to see
only the patches on and around the cell, types worse and knows little
more about its neighbors' types than the cell's own type implies, and
adding back the neighborhood estimate, computed with the target masked
out of its neighbors' crops, restores the typing score. Local
differences remain, however. We grouped cells by how many of their eight
nearest neighbors share their reference cell type, assigned from the
matched spatial transcriptomics; because the grouping uses these
reference types, it is a diagnostic, not something a deployed model
could compute. Where no neighbor shares the cell's type, the estimate
types worse than the cell's own embedding under both a linear and a
nonlinear probe. Where all neighbors do, it types better under the
nonlinear probe. The estimate is therefore a reading of the
neighborhood, not a copy of the cell; the uncertainty it reports is, on
average, higher at interfaces than in uniform tissue. The failure has a
simple explanation, which our title asks about: as far as cell types can
show, the main foundation model's cell embedding already carries its
neighborhood context. What a separate reading of the neighbors changes
is local rather than global.
\end{abstract}

\hypertarget{introduction}{%
\section{Introduction}\label{introduction}}

The tumor microenvironment is a spatially organized ecosystem in which
cancer cells interact with immune cells, fibroblasts, endothelial cells
and extracellular matrix, and those interactions bear on tumor growth,
immune evasion and response to treatment, so a cell is better understood
together with the cells around it than in isolation. Hematoxylin and
eosin (H\&E) staining is performed on essentially every resected tumor
as part of diagnosis, so H\&E sections exist at a scale no molecular
assay matches and carry the cellular morphology and tissue architecture
that spatial analysis needs. What is missing is a per-cell
representation from H\&E informative enough for downstream analysis such
as cell typing. We set out to add the neighborhood to such a
representation and so improve cell typing; this paper reports that it
did not, and why.

Histopathology foundation models offer one route to such a
representation, producing transferable embeddings from image crops
without task-specific labels \citep{chen2024uni, vorontsov2024virchow}.
Many are trained with view-invariance objectives, contrastive or
self-distillation \citep{oquab2024dinov2}, by encouraging augmented
views of an image to agree, which makes the objective depend on the
augmentations chosen: transformations meant to remove nuisance variation
can also suppress biologically meaningful morphology, and under
contrastive training cells that differ only in ways an augmentation
preserves may still be treated as negatives. Joint-embedding predictive
architectures (JEPAs) take a different route
\citep{assran2023ijepa, bardes2024vjepa}. Rather than defining
similarity through augmented pairs or reconstructing pixels, they
predict the latent representation of a hidden target from its visible
context. What that objective rewards is structure at a scale larger than
the target: to predict what is hidden, the encoder has to represent how
a region coheres, so the learned features carry global layout and
semantic context rather than local texture alone.

We borrow that objective but keep the encoder fixed, training only a
predictor that estimates a cell's embedding from its neighbors'
embeddings, the cell's own being withheld; the estimate is a reading of
the neighborhood that can be added to the cell's own embedding for
typing. A fixed encoder keeps the comparison clean: a jointly trained
encoder would move the cell's own embedding too, confounding what the
neighborhood adds with what adaptation did. We compare the estimate with
the cell's own embedding, alone and combined, on patient-held-out cell
typing (Section 3.1). To explain why it does not help, we measure where
the predictor's attention falls, mask the target out of its neighbors'
crops, since a neighbor's crop often also contains the target, and test
a cell-only embedding, in which the encoder sees only the patches on and
around the cell, alone and with the masked estimate added back (Section
3.2). Finally, we compare the two as representations and ask whether
typing, and the uncertainty the predictor reports, differ between
uniform tissue and the interfaces between cell types (Section 3.3).

\hypertarget{method}{%
\section{Method}\label{method}}

\hypertarget{from-jepa-to-cells}{%
\subsection{From JEPA to cells}\label{from-jepa-to-cells}}

A JEPA predicts the embedding of a masked region from the embeddings of
the visible regions. We apply the same idea with cells in place of image
patches, and call it SpatialCell-JEPA. The target is a single cell's
frozen embedding, and the context is the embeddings of its nearest
neighbor cells, with the target cell excluded from its own context.
Unlike the image case, the main design does not mask pixels: the target
embedding is computed in the usual way and is withheld only from the
context set.

\begin{figure}[t]
\centering
\begin{minipage}[c]{0.28\linewidth}
\includegraphics[width=\linewidth]{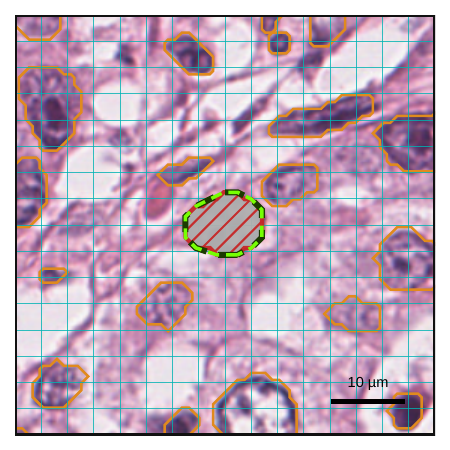}
\end{minipage}\hfill
\begin{minipage}[c]{0.69\linewidth}
\caption{\textbf{How the frozen embedding $m_i$ is built}, drawn on a held-out slide at the scale the
encoder actually sees. The field is one crop: nominally $56\,\mu\mathrm{m}$, realized as
$224$ pixels at $0.2522\,\mu\mathrm{m}$ per pixel, or $56.5\,\mu\mathrm{m}$. The encoder is a
patch-14 vision transformer, so that crop is $16 \times 16 = 256$ patch tokens of
$3.53\,\mu\mathrm{m}$, drawn as the lattice; a nucleus spans several of them. The target cell
carries its raw segmentation contour (solid, 41 vertices) and the convex hull of that contour
(dashed, 14 vertices), and is marked as the target. \emph{The hull is the pooling region}: each patch is weighted
by the fraction of its area inside the hull, and $m_i$ is that weighted mean of the patch tokens.
Appendix \ref{app:predictor} gives the weighting in full. Cells outlined in orange are among the
$K_c = 36$ nearest neighbors that form the context: for this cell 18 of the 36 fall inside the crop and 18 lie outside it, so what the predictor is
\emph{given} is wider than the crop, while what it \emph{attends to} lies mostly within it, as Section 3.2 shows.}
\label{fig:method}
\end{minipage}
\end{figure}

\hypertarget{predictor}{%
\subsection{Predictor}\label{predictor}}

Let \(m_i\) denote the frozen embedding of cell \(i\), pooled over the
convex hull of its segmented nucleus from a \(56\,\mu\mathrm{m}\) crop
as in Figure~\ref{fig:method}. A transformer predictor \(g\), drawn in
Figure~\ref{fig:predictor} and specified in
Appendix~\ref{app:predictor}, maps the context to an estimate of the
target, with positions entering through a shift-invariant Fourier
encoding relative to the target (\(56\,\mu\mathrm{m}\) predictor only;
Appendix \ref{app:predictor}). Cross-attention is used: the target query
reads the context tokens, while context tokens cannot read the target.
Each training sample has a single target, as at inference, so no other
target's position can reach its prediction (Appendix
\ref{app:predictor}).

The predictor has two outputs. It reads the frozen embeddings \(m_j\) of
the neighbors \(j \in N(i)\), where \(N(i)\) denotes the \(K_c\) cells
nearest to \(i\) by centroid distance, excluding \(i\) itself, together
with their positions \(x_j - x_i\) relative to the target. From these it
returns a mean \(\mu_i\), which lives in the same \(D\)-dimensional
space as \(m_i\) and is the estimate evaluated throughout this paper,
and a log-variance \(\log \sigma_i^2\) of the same width, one value per
embedding dimension, so the noise model is diagonal and heteroscedastic.
The predictor is fitted by maximum likelihood under a diagonal Gaussian,
which for a batch \(B\) and embedding dimension \(D\) gives, up to an
additive constant,

{\setlength{\abovedisplayskip}{3pt}\setlength{\belowdisplayskip}{3pt}
\begin{equation}
\mathcal{L} \;=\; \frac{1}{|B|}\sum_{i \in B} \sum_{d=1}^{D} \frac{1}{2}
\left[ \frac{\big(m_{id} - \mu_{id}\big)^2}{\sigma_{id}^2} \;+\; \log \sigma_{id}^2 \right].
\label{eq:nll}
\end{equation}}

At the optimum \(\sigma_{id}^2\) tracks the residual variance the
neighborhood cannot account for, so it estimates how predictable a cell
is from its context rather than being a free parameter. We call it
context-predictability: aleatoric in the sense of Kendall and Gal
\citep{kendall2017uncertainty}, irreducible ambiguity in the
neighborhood rather than uncertainty about the predictor's own weights.

\hypertarget{experimental-results}{%
\section{Experimental results}\label{experimental-results}}

The predictor is trained on 11.9 million cells from 31 in-house H\&E
whole-slide images of gastric cancer treated with immune checkpoint
inhibitors, and evaluated on 12 Visium HD slides from the same disease
setting sharing no patient with the training set. Embeddings come from
H-optimus-0 \citep{saillard2024hoptimus}, a frozen vision transformer of
the DINOv2 family \citep{oquab2024dinov2} with a 1536-dimensional
output, which carries the main result; Appendix~\ref{app:encoders}
repeats the comparison on Virchow2 \citep{zimmermann2024virchow2},
training-free at both crops and trained at the narrower one. Embeddings
are computed at a \(56\,\mu\mathrm{m}\) crop and, as a replication, a
bigger \(112\,\mu\mathrm{m}\) crop (448 pixels), each with its own
predictor. Nuclei on the training slides were segmented with CellViT++
\citep{horst2025cellvit}; on the Visium HD slides we use the HoverFast
\citep{liakopoulos2024hoverfast} nuclei from which the cell-type labels
were built, so every labeled cell is the cell we embed. Where both
segmenters were run on the same tissue, matched nuclei lie a median of
\(0.25\) to \(0.36\,\mu\mathrm{m}\) apart (Appendix
\ref{app:predictor}). The encoder is fixed in every main result; only
the predictor is trained. Typing is measured by leave-one-patient-out
(LOPO) cross-validation over the 12 slides, with a multinomial logistic
probe fitted inside each fold on 12,000 cells per slide at a fixed
regularization strength, scored by macro-F1 over the three classes, for
which chance is 0.333.

Visium HD captures messenger RNA on a continuous array of
\(2\,\mu\mathrm{m}\) squares \citep{oliveira2025visiumhd}, finer than a
cell, so transcripts can be grouped into cells rather than into spots
that mix several. Nuclei were segmented on the stained image and each
was expanded by 5 to \(6\,\mu\mathrm{m}\) to claim the surrounding bins
\citep{polanski2024bin2cell}, transcripts inside each expanded nucleus
were pooled, and each cell was typed by strict per-cell marker gating,
with cells too sparse to resolve left unassigned. We use the coarsest
level of that label set, three classes: tumor, immune and stromal. The
labels are therefore derived from RNA measured on the same tissue
section as the image, and no label is used in training the predictor.

Five arms share the same cells, folds and probe; Section 3.2 adds two
re-embedded variants. The arm \(m\) uses the cell's own embedding. The
arm \(\mu\) uses the predictor's estimate, which never observes the
target cell's embedding. The arm \(m \oplus \mu\) concatenates them. The
residual arm \(m - \mu\) is the part of the embedding the neighborhood
fails to explain. The arm \emph{nbr} replaces the learned predictor with
the arithmetic mean of the same neighbors, and requires no training.

\hypertarget{does-the-neighborhood-improve-cell-typing}{%
\subsection{Does the neighborhood improve cell
typing?}\label{does-the-neighborhood-improve-cell-typing}}

\begin{table}[h]
\centering
\small
\caption{\textbf{Cell typing, $56\,\mu\mathrm{m}$ crop.} Macro-F1, LOPO over 12 slides.
Logistic probe on unprojected features (pca0), directly or after a Nystroem kernel map;
inverse regularization $C=0.01$, fixed. $\Delta = \mu - m$ paired per fold; $\star$ = $p<0.05$ (11/12 folds).
Bigger crop, all four readouts: Appendix \ref{app:typing}.}
\label{tab:main}
\begin{tabular}{lrrr}
\toprule
readout & $m$ & $\mu$ & $\Delta$ \\
\midrule
logistic/pca0 & 0.6159 & 0.6191 & $+0.0032$ \\
nystroem/pca0 & 0.6174 & 0.6242 & $+0.0068^{\star}$ \\
\bottomrule
\end{tabular}
\end{table}

Table~\ref{tab:main} gives the comparison at the \(56\,\mu\mathrm{m}\)
crop; Appendix~\ref{app:typing} extends it to a bigger crop and all four
readouts. The neighbor-derived estimate \(\mu\), formed with the
target's own embedding withheld from its context set, types equivalently
to that embedding \(m\): the twelve-fold paired difference lies between
\(-0.0042\) and \(+0.0068\) macro-F1 across the eight entries of Table
\ref{tab:typing}, and every 90 percent confidence interval lies within
\(0.011\) of zero, so equivalence within \(\pm 0.02\), the gain we had
set in advance as the bar for an improvement, holds in all eight (two
one-sided tests, \(p \le 0.0004\)). The one entry at \(p<0.05\),
\(+0.0068\) under the Nystroem readout, is a third of that margin:
\(\mu\) matches \(m\) and is at most marginally better. The bigger crop
is a replication rather than a controlled crop-size contrast, because
its predictor also differs in depth (2 vs.~4 layers) and position
encoding (relative vs.~absolute) (Appendices \ref{app:predictor} and
\ref{app:typing}). A cell's three-class identity is thus recoverable
from its neighbors' embeddings about as well as from its own. In the
fifth of held-out cells where the probe on \(m\) has the lowest decision
margin, \(\mu\) gains \(+0.0167\) macro-F1 at 11 of 12 folds and, under
the logistic readout, no other quintile exceeds its detectable effect;
because the quintiles are cut on \(m\)'s own margin, this favors \(\mu\)
by construction and does not make \(\mu\) the better representation
(Appendix \ref{app:strata}). We also tested a training-free alternative
on the same cells and folds. At the \(56\,\mu\mathrm{m}\) crop, the
arithmetic mean of the same 36 neighbors types at 0.6063 and 0.6049 in
the two unprojected readouts, trailing the learned estimate by 0.0128
and 0.0193 at 9 of 12 folds and falling nominally below the cell's own
embedding as well (Appendix~\ref{app:values}). The learned predictor is
thus nominally ahead of a plain average, by less than 0.02 and below
what the design can detect.

Adding \(\mu\) to \(m\), the most direct test of our aim, does not help.
If \(m\) and \(\mu\) each carried type information the other lacks, a
probe given both should beat the better single arm; it does not. Under
the Nystroem readout the concatenation beats \(m\) (\(+0.0050\), 12 of
12 folds) but by less than \(\mu\) alone does (\(+0.0068\)). At the
\(56\,\mu\mathrm{m}\) crop, under the logistic readout, \(m \oplus \mu\)
reaches 0.6143 macro-F1 against 0.6191 for \(\mu\) alone and 0.6159 for
\(m\) alone, below both; across all four readouts it never beats the
better single arm by more than 0.0001. The residual \(m - \mu\) types at
0.5490 (Appendix \ref{app:values}), below either arm but well above the
0.333 chance level.

Neither result is an artifact of the readout. Projecting every arm to 64
principal components equalizes input width, so a concatenation cannot
win on dimension alone, and a Nystroem kernel approximation in place of
the linear probe allows a nonlinear boundary; neither changes the
picture (Appendix \ref{app:typing}), and in an earlier configuration no
difference between the two projections was significant (Appendix
\ref{app:readouts}). Nor is the result specific to one encoder. A
predictor trained on Virchow2 at the \(56\,\mu\mathrm{m}\) crop gives
\(\mu - m = -0.0022\), with six of twelve folds up, and, under a
different probe setting, concatenating the mean of the 12 nearest
neighbors' embeddings to \(m\) moves macro-F1 by \(-0.0038\) to
\(+0.0010\) on both encoders and both crops, none significant (Appendix
\ref{app:encoders}). Section 3.2 asks why reading the neighbors adds so
little.

\hypertarget{why-reading-the-neighbors-adds-little-the-context-is-already-in-the-embedding}{%
\subsection{Why reading the neighbors adds little: the context is
already in the
embedding}\label{why-reading-the-neighbors-adds-little-the-context-is-already-in-the-embedding}}

We read the first-layer cross-attention of the trained predictor over
the 36 context cells it is given, on four held-out slides (Appendix
\ref{app:attention}). It uses few of them, and near ones: the attention
entropy corresponds to an effective context of 7.35 cells, six neighbors
carry 86 percent of the mass, the most-attended neighbor is among the
eight nearest in 95 percent of cells, and the attention-weighted mean
distance is \(13.6\,\mu\mathrm{m}\) against \(27.0\,\mu\mathrm{m}\)
unweighted, well inside the \(28\,\mu\mathrm{m}\) half-width of the crop
the embedding was computed from. Conversely, \(m\) sees those neighbors:
its patch tokens have attended over the whole crop, so the neighbors
inside it are visible to \(m\) through the encoder's self-attention.
Retraining with 12 context cells instead of 36 moves typing by
\(-0.0008\), below the effect the test can resolve, as expected if about
seven are used (Appendix \ref{app:context}).

Cells are assigned to the nearest node of a 112 pixel grid and encoded
in one forward pass over a 224 pixel crop, so a neighbor's embedding is
pooled from patch tokens that have attended over a region that usually
contains the target. Masking tests whether \(\mu\) matches \(m\) only by
copying the target through these shared crops. For every evaluation cell
we re-embedded each neighbor whose crop contains the target with the
target's patch tokens (those within \(4\,\mu\mathrm{m}\) of its hull)
removed from attention in every block, which changes on average 24 of
the 36 context embeddings, and retrained the predictor on masked context
(Appendix \ref{app:masking}). Masking lowers \(\mu\)'s typing by 0.0047
macro-F1 against a predictor retrained on unmasked context (lower in 10
of 12 folds), and the paper's predictor applied to masked context loses
0.0054, so part of \(\mu\)'s score did come from the target; removing as
many patches away from the target changes nothing (\(+0.0000\)). The
masked \(\mu\) still adds nothing to \(m\): \(m \oplus \mu\) types at
0.6146 against 0.6159 for \(m\) (\(-0.0014\), higher in 6 of 12 folds),
even with the target masked out.

The converse test removes the neighborhood from the cell. The embedding
\(m\) pools patch tokens over the cell's nucleus, and those tokens have
attended over the whole crop. The cell-only embedding
\(m_{\mathrm{cell}}(r)\) pools the same tokens from the same crop, with
every patch farther than \(r\) \(\mu\mathrm{m}\) from the nucleus
removed from attention, so the encoder sees little beyond the cell
(Appendix \ref{app:isolation}). It lowers typing from 0.6159 to 0.5876
at \(r = 4\) (lower in 11 of 12 folds, meeting our pre-set criterion of
a 0.02 drop in at least 8 of 12), and less as more is kept (0.6128 at
\(14\,\mu\mathrm{m}\)). Adding the masked \(\mu\) restores 0.6120, not
distinguishable from \(m\). A ridge probe for the type fractions of the
eight nearest neighbors scores \(R^2 = 0.447\) from \(m\) but 0.255 from
the cell-only embedding, near the 0.246 reached from the cell's own
label alone. As far as cell types can show, the context is in the cell's
own embedding.

\hypertarget{different-representations-and-differences-between-neighborhoods}{%
\subsection{Different representations, and differences between
neighborhoods}\label{different-representations-and-differences-between-neighborhoods}}

Section~3.2 accounts for the average and not for the variation around
it. Pooled over all held-out cells, \(\mu\) and \(m\) type alike
(Section~3.1); grouped by the composition of the neighborhood, \(\mu\)
is better in uniform tissue under the nonlinear readout and worse where
none of a cell's neighbors shares its type.

Equivalent typing does not imply equivalent representations. Measured on
the same 12 slides, 30,000 cells each, \(\mu\) reaches a median cosine
of 0.809 to the cell's own embedding, 0.734 once each slide's mean is
removed, and reconstructs it with \(R^2 = 0.532\), or 0.511 within
slide: it shares most of \(m\)'s direction but explains only about half
the cell-to-cell variation, and supports the same three-class decision
without being a copy.

Grouping cells by the tissue they sit in shows where \(\mu\) and \(m\)
differ. For each held-out cell we take the fraction of its eight nearest
neighbors carrying the same reference type. The extremes are
recognizable configurations: a cell whose neighbors all share its type
sits inside a tumor nest, an immune aggregate or a stromal band, while a
cell with no neighbor of its own type is at an interface or
infiltrating. We call these strata homogeneous (uniform tissue) and
unmatched, and the rest mixed; the unmatched stratum is 52 percent
immune against a cohort rate of 19 percent (medians over folds). The
grouping reads the reference labels of the held-out cells, so it is a
diagnostic of where the estimate succeeds, not a selection a deployed
method could make, and the unmatched stratum is small, about 4 percent
of cells. Write \(\sigma^2\) for the mean of \(\sigma_{id}^2\) over the
embedding dimensions; the typing difference and \(\sigma\) vary in
opposite directions across the strata. Under the Nystroem readout, in
uniform tissue \(\mu\) gains 0.0265 macro-F1 over \(m\) in 11 of 12
folds, at the lowest \(\sigma\) of the three strata; in the unmatched
stratum \(\mu\) falls 0.0192 below \(m\) in 12 of 12 folds and
\(\sigma\) rises, 0.403 against 0.378. On that readout the ordering is
monotone, every contrast exceeds the smallest effect the design can
detect, and the gain in uniform tissue replicates when the grouping uses
36 neighbors (Appendix \ref{app:homogeneity}). Under the logistic
readout only the loss in the unmatched stratum is detectable,
\(-0.0205\) in 11 of 12 folds; the gain in uniform tissue, \(+0.0061\),
falls below its own detectable effect. Under the Nystroem readout the
same appendix breaks the contrast down by class: the gain in uniform
tissue is broad, tumor \(+0.0204\) recall in 11 of 12 folds and immune
\(+0.0154\) in 10 of 12, while the loss falls on unmatched cells,
stromal \(-0.0418\), lower in 11 of 12 and tied in the twelfth. For
typing, neighborhood information helps where the tissue is uniform,
detectably so under the nonlinear readout, and misleads at interfaces;
\(\sigma\), which uses no labels, tracks that split on average.

\hypertarget{discussion-and-limitations}{%
\section{Discussion and limitations}\label{discussion-and-limitations}}

Reading a cell's neighbors with a JEPA-style predictor did not improve
cell typing, and the reason answers our title's question: as far as
three-class typing can resolve it, the H-optimus-0 cell embedding at the
\(56\,\mu\mathrm{m}\) crop already contains the neighborhood context a
predictor reads from the surrounding cells. Adding that context to the
cell's own embedding does no better than the better of the two alone at
the \(56\,\mu\mathrm{m}\) crop (Section 3.1), and the cell-only
embedding loses typing that the masked neighborhood estimate gives back
(Section 3.2). The shared crops leak target information into \(\mu\);
that leak can only raise the score of \(\mu\), and with it removed
\(m \oplus \mu\) stays at the level of \(m\) (Section 3.2).

Changing the encoder is the other way to add context besides a
predictor, and our one attempt did not work: adapting H-optimus-0 with
low-rank adapters on the same predictive objective, at the
\(112\,\mu\mathrm{m}\) crop and on a corpus that includes sections from
8 of the 12 evaluation patients, did not improve macro-F1 under the same
leave-one-patient-out folds (\(-0.0027\), 6 of 12 folds up; Appendix
\ref{app:lora}). The run improved held-out negative log-likelihood
(Equation \ref{eq:nll}, up to a constant, so it can be negative) from
\(-234\) after its first epoch to a best of \(-500\), so it learned its
objective without converting that into cell-type discriminability: a
misalignment between context-predictability and the property we measure,
not a demonstration that encoder adaptation cannot help. One untuned run
that adapted the encoder with the cell-type labels themselves, the most
favorable case, moved patient-held-out macro-F1 by \(+0.0023\) (7 of 12
folds, \(p = 0.57\), minimum detectable effect about 0.016; Appendix
\ref{app:lora}), so we found little for an encoder change to recover on
this cohort.

Unlike a JEPA, the main design keeps the encoder fixed, so the predictor
is the artifact we report rather than scaffolding. That choice gives up
representation learning, but it gives the comparison a fixed reference
and supplies \(\sigma\), which a frozen encoder does not provide on its
own.

The difference between strata plausibly reflects the tissue: a
neighbor-derived description is informative where tissue is locally
uniform and misleading where a cell is the exception. What the learned
predictor adds is a reading of the neighbors that types nominally better
than their plain average, and a \(\sigma\) that uses no labels and is,
on average, higher at interfaces than in uniform tissue. That holds for
groups of cells rather than single cells: per cell, \(\sigma\) tracks
neighborhood mixing only weakly, at a rank correlation of 0.106 against
0.341 with the embedding norm (Appendix \ref{app:homogeneity}).

The failure could also reflect a ceiling on typing rather than on the
representation, a possibility attention cannot test. In an earlier
configuration, a random split instead of a patient-held-out one raises
macro-F1 on \(m\) from 0.596 to about 0.71 (Appendix \ref{app:values}),
so the labels allow much higher scores and the patient-held-out score is
not capped by label noise alone.

The limits are these. The evaluation is twelve patients from one
institution, one assay and three classes, so neither the ceiling nor the
effect sizes should be extrapolated. Context is measured here only
through cell types, the cell's own three-class type and the types of its
eight nearest neighbors; whether the embedding also carries finer
properties of the neighborhood, such as cell states or spatial
arrangement, is not tested. One margin is smaller than what the design
can detect: the reduced-context test has a minimum detectable effect of
0.0085 against a margin of 0.005 (Appendix \ref{app:context}), so it
establishes the absence of a large effect, not of an effect. The
attention measurement covers H-optimus-0 at the \(56\,\mu\mathrm{m}\)
crop. The cell-only test masks most of the crop, far from the encoder's
training regime, and part of its drop may be slide-level staining signal
(Appendix \ref{app:isolation}). The random-split ceiling rests on two
draws, and the per-class and slide-composition analysis (Appendix
\ref{app:perclass}) is a slide-level split with six slides per stratum.
And the labels themselves carry error: RNA is an indirect readout of
cell identity, and Visium HD measures \(2\,\mu\mathrm{m}\) bins, so a
cell-level type required segmenting nuclei, expanding them and pooling
bins within them before any label was assigned.

\label{ms:endmain}

\bibliographystyle{unsrtnat}
\bibliography{refs.bib}

\appendix
\section*{Code and data availability}

The evaluation data are patient-derived tissue sections and their
matched spatial transcriptomics, held at a single institution and not
publicly available. The image encoders and the nucleus segmentation
models are public and are cited in Section 3. The predictor and the
evaluation protocol are specified in full in Sections 2.2 and 3 and
Appendix A, covering the token construction, the position encoding, the
attention masking, the head, the sampling rule, the optimizer settings
and the probe, so the method is reimplementable from the paper alone.
The per-fold and per-slide result tables that the analysis consumes,
which are the files named as the source of each table in the appendices,
with slides numbered as in Appendix \ref{app:composition}, together with
the analysis code that produces them, are available at
\url{https://github.com/hwanglab/SpatialCell-JEPA}. Those tables are
aggregate statistics and carry no patient-level information, so every
table in this paper, and the masking, cell-only and confidence-interval
results of Section 3, can be regenerated and checked from them; what
they do not permit is rerunning the feature extraction, which requires
the images.

\section*{Responsible use}

Cell typing from H\&E is a research measurement here, not a diagnostic,
and the limits in Section 4 bound where it can be trusted: one disease
setting, one institution, twelve patients, and reference labels that are
themselves derived rather than observed. Two cautions follow from the
results themselves. The predictor's uncertainty is on average higher
where a neighbor-derived description is less reliable, but per cell it
tracks the embedding norm more than neighborhood mixing, so it should
not be used to accept or reject individual cells. And because the
estimate degrades where a cell is a local exception, the cells it serves
worst are unmatched stromal cells and the infiltrating immune cells that
make up half of the unmatched group, so a downstream claim about immune
phenotype should be checked against a molecular readout rather than
taken from imaging alone.

\section{Predictor architecture and training}
\label{app:predictor}

This appendix specifies the predictor \(g\) of Section~2.2. Every value
is that of the two runs behind Table~\ref{tab:typing}; where the two
differ, the \(56\,\mu\mathrm{m}\) run is given first.

\begin{figure}[h]
\centering
\includegraphics[width=0.55\linewidth]{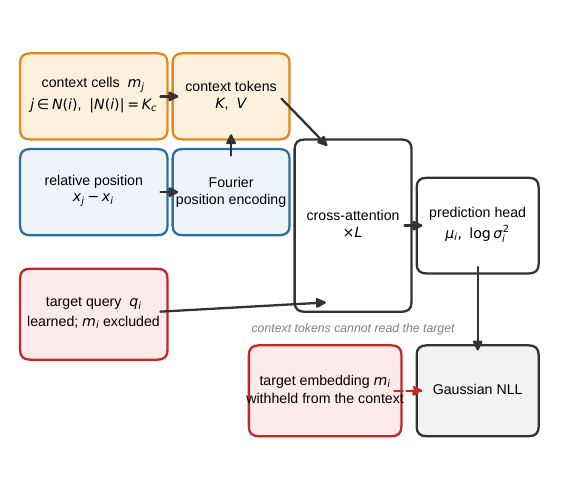}
\caption{\textbf{The predictor.} Context embeddings and their positions relative to the target
enter as tokens; a learned query reads them by cross-attention, and a head emits a mean $\mu_i$
and a log-variance. The target contributes no feature, only a query token at its position, as
the target-query equation below specifies.}
\label{fig:predictor}
\end{figure}

\paragraph{Context tokens.}

The predictor works on tokens of width \(d_p = 384\). Each context cell
\(j \in N(i)\) contributes one,

\begin{equation}
c_j \;=\; W_c\, m_j \;+\; \mathrm{PE}\big(x_j - x_i\big) \;+\; s_{\mathrm{ctx}},
\qquad j \in N(i),
\end{equation}

where \(W_c \in \mathbb{R}^{d_p \times D}\) projects from the frozen
embedding dimension \(D = 1536\) of H-optimus-0, and
\(s_{\mathrm{ctx}} \in \mathbb{R}^{d_p}\) is a learned embedding shared
by all context tokens. Coordinates enter as offsets to the target, so
the encoded geometry is translation invariant by construction rather
than by augmentation. This holds for the 56 micron predictor; the 112
micron predictor of Table \ref{tab:typing} encodes absolute positions.

\paragraph{Position encoding.}

Positions are encoded by random Fourier features,

\begin{equation}
\mathrm{PE}(u) \;=\; W_p
\begin{bmatrix} \sin\!\big(2\pi \Omega^{\top} u / \lambda\big) \\[2pt]
                \cos\!\big(2\pi \Omega^{\top} u / \lambda\big) \end{bmatrix},
\qquad \Omega \in \mathbb{R}^{2 \times F},\; F = 32,\; \lambda = 64\,\mu\mathrm{m}.
\end{equation}

The frequency matrix \(\Omega\) has standard normal entries, is drawn
once and held fixed; only \(W_p \in \mathbb{R}^{d_p \times 2F}\) is
trained. The length scale \(\lambda\) divides the coordinates before the
sinusoids and so fixes the range over which position stays legible.

\paragraph{Target query.}

The target contributes a single token carrying no feature,

\begin{equation}
q_i \;=\; z \;+\; \mathrm{PE}(0) \;+\; s_{\mathrm{tgt}},
\end{equation}

with \(z \in \mathbb{R}^{d_p}\) a learned mask token and
\(s_{\mathrm{tgt}}\) its own slot embedding, which is what distinguishes
it from a context token sitting at the same coordinates. The target
embedding \(m_i\) is therefore never an input to the network; it enters
only through the loss.

\paragraph{Attention.}

The \(K_c\) context tokens and the target query pass through an
\(L\)-layer pre-norm transformer encoder with 8 heads, feed-forward
width \(4 d_p\) and dropout 0.1, with \(L = 2\) at the
\(56\,\mu\mathrm{m}\) crop and \(L = 4\) at \(112\,\mu\mathrm{m}\). A
boolean mask stops the context and the other targets from attending to a
target token, while each token keeps its own self-edge, since a fully
masked attention row leaves the softmax undefined. Blocking only the
direct target-to-target edge is not sufficient at depth greater than
one: with context-to-target edges open, the context absorbs the target
positions in the first layer and a target reads them back in the second.
We confirmed the two-hop path by perturbing one target's position and
measuring the change at the others, and the fully blocked variant is
used in every run reported here. The mask matters only when targets
share a neighborhood, which the reported runs never do.

\paragraph{Heads.}

Writing \(h_i\) for the encoder output at the target query, two linear
maps give

\begin{equation}
\mu_i \;=\; W_{\mu} h_i, \qquad
\log \sigma_i^2 \;=\; \mathrm{clip}\big(W_{\sigma} h_i,\, -7,\, 7\big),
\qquad W_{\mu}, W_{\sigma} \in \mathbb{R}^{D \times d_p}.
\end{equation}

The output width is pinned to \(D\) by the frozen target space. The
clamp bounds each variance to \([e^{-7}, e^{7}]\), which keeps the
reciprocal in Equation~\ref{eq:nll} finite; fewer than 0.1 percent of
dimensions sit at either end.

\paragraph{Sampling.}

One training sample is one target cell together with its \(K_c\) nearest
neighbors by centroid distance, with \(K_c = K - \tau K\) for \(K = 48\)
and \(\tau = 0.25\), so \(K_c = 36\), the value quoted throughout the
paper; each sample carries one target. Context is anchored on the target
rather than on a separate center cell. This choice matters: under
center-anchored sampling on average only 17.9 of a target's own 36
nearest neighbors reach its context, so training and inference would not
be reading the same neighborhood.

\paragraph{Optimization.}

AdamW at learning rate \(3\times10^{-4}\) with weight decay 0.05, batch
256, 500 steps per epoch, 200 epochs, seed 0. Five percent of cells per
slide are held out for validation and scored on 60 batches per epoch.
Early stopping was disabled for both reported runs, so the weights
evaluated are the final ones rather than a selected checkpoint.

\paragraph{Hull pooling, in full.}

The frozen embedding is a weighted mean over the patch tokens \(P_p\) of
the crop, \(m_i = \sum_p w_p P_p / \sum_p w_p\), where \(w_p\) is the
fraction of patch \(p\)'s area falling inside the convex hull of the
cell's segmentation contour, taken at zero margin. For the cell drawn in
Figure~\ref{fig:method}, 12 of the 256 patches receive nonzero weight
and those weights sum to 5.5 patch equivalents. Hull and contour nearly
coincide by construction, the hull adding 3 to 4 percent of area.

\paragraph{Two segmenters.}

Training cells come from CellViT++ and evaluation cells from the
HoverFast nuclei behind the Visium HD labels. On 12 regions of each of
three evaluation slides segmented both ways, 8,073, 15,571 and 17,826
nuclei match, at a median centroid distance of 0.25 to 0.36 microns, and
the median cosine between their pooling weights is 0.993 to 0.995, with
9 to 11 percent of matched nuclei below 0.9. The two differ mainly in
which nuclei they detect: 9 to 11 percent of HoverFast nuclei and 10 to
17 percent of CellViT++ nuclei have no counterpart. Source:
\texttt{20260802\_220106\_t2\_pooling\_and\_segmenter\_geometry}.

\paragraph{Figure \ref{fig:method} rendering caveats.}

Two properties of the figure are illustrative rather than exact, and
were moved here from the caption. Nucleus outlines were contoured from a
\(0.93\,\mu\mathrm{m}\) per pixel segmentation mask and scaled up, so
their size is accurate but their fine shape is not resolved at that
magnification. And in production each cell is assigned to the nearest
node of a tile grid rather than being centered exactly, so the lattice
phase relative to the nucleus is illustrative. The patch size, the crop
size and the hull are exact.

\paragraph{Capacity not used here.}

The module also accepts coarse region tokens at wider scales and a
target-centered self-tile token, each with its own input projection and
slot. Neither reported run enables either one: both are trained on
per-cell context alone. We note them only because the module exposes
them, and no result in this paper depends on either.

\section{Cell typing, full table}
\label{app:typing}

\begin{table}[h]
\centering
\small
\caption{\textbf{Cell typing, H-optimus-0.} Macro-F1, three classes (chance $0.333$),
leave-one-patient-out over 12 slides, 12,000 cells each, $C=0.01$ fixed. $\Delta = \mu - m$ paired
per fold; $\star$ = the one entry at $p<0.05$ (11/12 folds, $p=0.0034$). \emph{The two crop blocks are
not a controlled crop-size contrast}; the two predictors also differ in depth and position-encoding
frame.
Ablations: Appendix \ref{app:readouts}.}
\label{tab:typing}
\begin{tabular}{llrrrr}
\toprule
crop & arm & logistic/pca0 & logistic/pca64 & nystroem/pca0 & nystroem/pca64 \\
\midrule
$56\,\mu\mathrm{m}$  & $m$      & 0.6159 & 0.6201 & 0.6174 & 0.6182 \\
                     & $\mu$    & 0.6191 & 0.6220 & 0.6242 & 0.6228 \\
                     & $\Delta$ & $+0.0032$ & $+0.0020$ & $+0.0068^{\star}$ & $+0.0045$ \\
\midrule
$112\,\mu\mathrm{m}$ & $m$      & 0.6190 & 0.6236 & 0.6263 & 0.6264 \\
                     & $\mu$    & 0.6148 & 0.6258 & 0.6286 & 0.6280 \\
                     & $\Delta$ & $-0.0042$ & $+0.0022$ & $+0.0023$ & $+0.0016$ \\
\bottomrule
\end{tabular}
\end{table}

Source: \(56\,\mu\mathrm{m}\) from
\texttt{20260818\_t2\_d2\_pe\_typing/perel\_*}; \(112\,\mu\mathrm{m}\)
from \texttt{20260816\_193412\_t2\_specmodel\_fov112\_all\_readouts},
with per-fold inputs in \texttt{20260815\_corpus31\_typing\_fov112} and
\texttt{20260816\_pe\_absolute\_control}. Paired 90 percent confidence
intervals and equivalence tests for all eight entries:
\texttt{20261020\_camera\_ready\_delta\_ci/delta\_ci.tsv}.

\section{Readout ablations: PCA and nonlinear probes}
\label{app:readouts}

All four readouts of Table~\ref{tab:typing} share cells, folds, seed and
\(C=0.01\). The \texttt{pca64} columns project every arm to 64 principal
components, fitted on the training folds only, so that a concatenated
arm cannot win on input width alone; the \texttt{nystroem} columns
replace the linear probe with a Nystroem RBF approximation followed by
the same logistic regression. Paired differences between the two
projections, same 12 slides, are small and none is significant, which
supports the statement in Section 3.1 that projection does not change
the picture.

\begin{table}[h]
\centering
\small
\begin{tabular}{llrrr}
\toprule
feature set & arm & $\Delta$ (pca64 $-$ pca0) & folds up & $p$ (Wilcoxon) \\
\midrule
$112\,\mu\mathrm{m}$ & $m$          & $+0.0002$ & 7/12 & 0.850 \\
                     & $\mu$        & $+0.0008$ & 8/12 & 0.233 \\
                     & $m\oplus\mu$ & $+0.0004$ & 9/12 & 0.470 \\
\midrule
$56\,\mu\mathrm{m}$  & $m$          & $+0.0015$ & 8/12 & 0.380 \\
                     & $\mu$        & $-0.0010$ & 5/12 & 0.689 \\
                     & $m\oplus\mu$ & $+0.0006$ & 7/12 & 0.622 \\
\bottomrule
\end{tabular}
\end{table}

Source: \texttt{20260815\_t2\_pca\_nonlinear}.

Two cautions on this table. It uses a within-fold split that trains on
five slides rather than eleven, so its absolute values are lower than
Table~\ref{tab:typing} and the two are not interchangeable; only the
paired differences are read here. Its readout is Nystroem throughout,
and its \(\mu\) comes from the predictors of that earlier configuration,
not those of Table \ref{tab:typing}.

\section{A second foundation model}
\label{app:encoders}

Identical cells, folds and seed; only the feature matrix changes.
\texttt{nbr12} is the training-free arithmetic mean of the 12 nearest
neighbors' embeddings, which asks whether neighbor context adds anything
at all without a trained predictor in the path. Adding it to the cell's
own embedding never helps by more than 0.0010 on either encoder or
either crop width.

\begin{table}[h]
\centering
\small
\begin{tabular}{llrrrrr}
\toprule
encoder & crop & $m$ & $m\oplus\mathrm{nbr}12$ & paired $\Delta$ & folds won & $p$, paired $t$ \\
\midrule
Virchow2     & $56\,\mu\mathrm{m}$  & 0.6156 & 0.6166 & $+0.0010$ & 9/12 & 0.862 \\
Virchow2     & $112\,\mu\mathrm{m}$ & 0.6165 & 0.6130 & $-0.0036$ & 7/12 & 0.382 \\
H-optimus-0  & $56\,\mu\mathrm{m}$  & 0.6169 & 0.6166 & $-0.0003$ & 8/12 & 0.963 \\
H-optimus-0  & $112\,\mu\mathrm{m}$ & 0.6230 & 0.6193 & $-0.0038$ & 6/12 & 0.458 \\
\bottomrule
\end{tabular}
\end{table}

Source: \texttt{20260820\_t2\_virchow2\_redundancy\_2x2}; the trained
Virchow2 predictor, \texttt{20260830\_t2\_virchow2\_replication}.

The neighbor-only arm is weaker than the cell alone on every
combination, between 0.6047 and 0.6109. This matches Appendix
\ref{app:values}, where the 36-neighbor average also nominally trails
\(m\).

\paragraph{A trained predictor on the second encoder.}

The rows above use no trained predictor. We also trained the predictor
on Virchow2 embeddings, over the same corpus of thirty-one slides with
patients held out, at the 56 micron crop, and applied it to the same
twelve evaluation slides. Its output types at \(-0.0022\) against the
cell's own embedding, with six of twelve folds up, and the concatenation
of the two at \(-0.0015\). That is equivalence within the same
\(\pm 0.02\) margin (90 percent interval \(-0.0134\) to \(+0.0090\)),
though less tight than for H-optimus-0.

These values are not a fifth row of the table above, and four
differences keep them apart. The probe is logistic at \(C=0.01\) on
unreduced features, where the rows above use \(C=1.0\) on 64 principal
components. It is fit on 12,000 cells per slide rather than 25,000. The
Virchow2 embeddings come from a cache rebuilt with the same pooling code
used for H-optimus-0, which the earlier Virchow2 cache did not share.
And no trained predictor exists for Virchow2 at the 112 micron crop,
because the training corpus was cached at 56 microns alone, so the
trained comparison covers one crop width where the training-free one
covers two. We therefore give the paired difference, which is formed
within one set of folds, and not the absolute macro-F1, which is not on
the scale of the values above.

\section{Adapting the encoder with low-rank adapters}
\label{app:lora}

The main design keeps the encoder frozen. Changing the encoder is the
other way to add context (Section 4), so we also attached low-rank
adapters (rank 16, \(\alpha=32\)) to the query-key-value projections of
the last two attention blocks of H-optimus-0 and trained them on the
same predictive objective, leaving all other blocks frozen; 196,608
parameters are trainable. The adapted encoder was then evaluated exactly
as the frozen one, same 12 slides, same leave-one-patient-out folds,
with the earlier probe (logistic, \(C=1.0\), 25,000 cells per slide), so
the frozen value is not that of Table \ref{tab:typing}; \(\pm\) is the
population standard deviation across the 12 folds.

\begin{table}[h]
\centering
\small
\begin{tabular}{lrr}
\toprule
encoder, $112\,\mu\mathrm{m}$ crop & LOPO macro-F1 & random-split macro-F1 \\
\midrule
H-optimus-0, frozen           & $0.6200 \pm 0.0609$ & 0.7217 \\
H-optimus-0, adapted (LoRA)   & $0.6173 \pm 0.0705$ & 0.7251 \\
\bottomrule
\end{tabular}
\end{table}

Source: \texttt{20260812\_165416\_t2\_Ld60ep50\_frozen\_vs\_adapted}.

Adaptation does not change the picture: the patient-held-out score moves
by \(-0.0027\) while the random-split score moves by \(+0.0034\), so the
generalization gap widens slightly rather than closing. Note this arm is
at the \(112\,\mu\mathrm{m}\) crop, not the \(56\,\mu\mathrm{m}\) spec
point used elsewhere, so it is evidence that the pattern is not specific
to a frozen encoder and not a like-for-like substitute for any row of
Table \ref{tab:typing}. Held-out negative log-likelihood fell from
\(-234\) after the first epoch to \(-500\) at its best.

Two properties of this run are worth recording, because both cut against
the easy explanations for its result. It is not a collapse: the online
embedding's per-dimension standard deviation rose over training, from
0.595 to 0.631 against a frozen-encoder median of 0.599, and the
variance hinge \citep{bardes2022vicreg} was inactive at every one of the
52 epochs. And the adaptation corpus is not patient-disjoint from the
evaluation set: 8 of the 12 evaluation patients contributed a different
section of the same block to the 84-section corpus, which if anything
favors the adapted encoder. It was therefore neither degenerate nor
patient-naive, and still did not improve.

As a favorable case for any change to the encoder we also trained it
with the labels. Adapters (rank 16, \(\alpha = 32\)) on blocks 32 to 39
were trained together with a linear three-class head on the reference
labels of the 11 training slides of each fold, against the same head on
the frozen embedding, with class-balanced cross-entropy for 10,000
steps, the checkpoint chosen by validation macro-F1 on held-back cells
of the training slides, and no hyperparameter tuned. On the held-out
slide the adapted encoder scores \(+0.0023\) macro-F1 above the frozen
one (7 of 12 folds, Wilcoxon \(p = 0.57\); head 0.6227, adapted 0.6249),
with a minimum detectable effect at 80 percent power of about 0.016.
Even an encoder given the labels does not move patient-held-out typing
on this cohort. This is a single untuned setting, so it bounds rather
than proves the ceiling.

\section{Masking the target from its neighbors' crops}
\label{app:masking}

Each context embedding \(m_j\) is pooled from the grid tile its cell is
assigned to, and that tile often contains the target. For every target
we re-ran the encoder on each such tile with the target's patch tokens,
those overlapping its convex hull dilated by 4 microns, masked as
attention keys in every block, which is equivalent to deleting them, and
re-pooled the affected neighbors over their remaining patches. Neighbors
whose tile does not touch the target keep their cached embedding, and
the target's own \(m\) is never changed. An empty mask through the same
path reproduces the cached embeddings. On average 24.2 of the 36 context
embeddings change per target (19.3 to 31.1 across slides). A control
removes the same number of patches displaced away from the target, so
the target stays visible, which separates removing the target from
removing tokens.

The paper's sampler draws a fresh neighborhood at every step, which
cannot be masked per target at that volume, so all retrained arms share
a fixed pool of 300,000 training targets from the 31 training slides,
each with its 36 nearest neighbors, and the paper's architecture and
schedule: R0 on unmasked context, R1 on target-masked context and R2 on
control-masked context. Each is applied to the evaluation cells with the
same kind of context it was trained on. A fourth arm applies the paper's
trained predictor, without retraining, to target-masked and
control-masked context. The fixed pool costs little: R0's \(\mu\) is
within \(0.0027\) of the paper's. Typing follows Table \ref{tab:main}:
logistic probe, no projection, \(C = 0.01\), 12 folds, 12,000 cells per
slide; \(m\) reproduces 0.6159 in every arm.

\begin{table}[h]
\centering
\small
\begin{tabular}{lrrrr}
\toprule
comparison & A & B & $\Delta = A - B$ & folds $A>B$ \\
\midrule
$\mu$, target-masked vs unmasked (R1 vs R0)              & 0.6117 & 0.6164 & $-0.0047$ & 2/12 \\
$\mu$, target-masked vs control-masked (R1 vs R2)        & 0.6117 & 0.6164 & $-0.0047$ & 5/12 \\
$\mu$, control-masked vs unmasked (R2 vs R0)             & 0.6164 & 0.6164 & $+0.0000$ & 7/12 \\
$\mu$, paper predictor, target-masked vs paper           & 0.6137 & 0.6191 & $-0.0054$ & 2/12 \\
$\mu$, paper predictor, control-masked vs paper          & 0.6192 & 0.6191 & $+0.0001$ & 5/12 \\
$m \oplus \mu$ vs $m$, target-masked (R1)                & 0.6146 & 0.6159 & $-0.0014$ & 6/12 \\
$m \oplus \mu$ vs $m$, unmasked (R0)                     & 0.6130 & 0.6159 & $-0.0029$ & 3/12 \\
\bottomrule
\end{tabular}
\end{table}

Source: \texttt{20261104\_t2\_maskctx\_typing/paired.tsv}; context slots
changed by the mask,
\texttt{20261106\_t2\_release\_supplement/masking\_changed\_context.tsv}.

Masking the target lowers \(\mu\) and masking elsewhere does not, so the
neighbors' crops did carry some information about the target into
\(\mu\); the two target-versus-unmasked contrasts reach Wilcoxon
\(p = 0.04\). The concatenation, the quantity the paper's conclusion
rests on, is unaffected. We had fixed one criterion before running the
experiment, that masked \(m \oplus \mu\) beats \(m\) by at least
\(0.02\) in at least 8 of 12 folds, which would have meant the masked
neighborhood adds to the cell's own embedding. It is not met.

\section{The cell-only embedding}
\label{app:isolation}

For each evaluation cell we re-ran the encoder on the tile its \(m\) was
pooled from, keeping only the patch tokens that overlap the cell's
convex hull dilated by \(r\) microns and masking every other patch token
as an attention key in every block, as in Appendix \ref{app:masking}.
The cell-only embedding \(m_{\mathrm{cell}}(r)\) is pooled over the same
hull with the same weights as \(m\), so the pooled region is unchanged
and only what those tokens could attend to is removed. An empty mask
through the same path reproduces the cached \(m\). We used \(r = 4\), 8
and 14 microns; at \(r = 4\) a median of about 20 of the 256 patch
tokens is kept. At \(r = 4\) the kept region is the region removed from
the neighbors' tiles in Appendix \ref{app:masking}, so
\(m_{\mathrm{cell}}(4)\) and the masked \(\mu\) (R1) see disjoint
pixels. Typing follows Table \ref{tab:main}, and \(m\) reproduces
0.6159. We fixed one criterion for typing and one for the neighbor probe
before the run, the same for both: \(m\) beats \(m_{\mathrm{cell}}(4)\)
by at least \(0.02\) in at least 8 of 12 folds, in macro-F1 for typing
and in macro \(R^2\) for the probe. Both are met.

\begin{table}[h]
\centering
\small
\begin{tabular}{lrrr}
\toprule
& $r = 4$ & $r = 8$ & $r = 14$ \\
\midrule
$m_{\mathrm{cell}}(r)$                              & 0.5876 & 0.6045 & 0.6128 \\
$m_{\mathrm{cell}}(r) \oplus \mu$, masked (R1)      & 0.6120 & 0.6145 & 0.6139 \\
$m - m_{\mathrm{cell}}(r)$, folds $m$ higher         & $+0.0283$, 11/12 & $+0.0114$, 10/12 & $+0.0032$, 10/12 \\
$m - (m_{\mathrm{cell}}(r) \oplus \mu)$, folds       & $+0.0039$, 7/12 & $+0.0015$, 6/12 & $+0.0020$, 7/12 \\
neighbor probe, macro $R^2$ ($m$: 0.447)            & 0.255 & 0.347 & 0.408 \\
neighbor centers inside, median ($m$: 24)           & 2 & 4 & 9 \\
\bottomrule
\end{tabular}
\end{table}

Source: \texttt{20261105\_t2\_isocell\_typing}, with the neighbor probe
in \texttt{nbr\_composition} and the neighbor counts in
\texttt{kept\_neighbors}.

Typing is macro-F1 with \(m\) at 0.6159; Wilcoxon \(p\) for
\(m - m_{\mathrm{cell}}\) is 0.027, 0.064 and 0.15. The neighbor probe
is a ridge regression, its penalty chosen inside the training folds,
from an embedding to the fractions of immune, stromal and tumor cells
among the cell's eight nearest labeled neighbors, scored as macro
\(R^2\) on the held-out slide; \(m\) is higher than
\(m_{\mathrm{cell}}(4)\) in 12 of 12 folds (\(p = 0.0005\)). A reference
that uses only the cell's own label, which no deployable model has,
reaches 0.246: the cell-only embedding knows little more about its
neighbors than the cell's type implies.

Counting the neighboring cells whose centers fall inside the kept
patches gives a median of 2, 4 and 9 at 4, 8 and 14 microns, against 24
for the full crop. Keeping 14 microns, about a third of the tile,
restores typing to within about 0.003 of the full crop and most of the
neighbor information, at a radius holding a median of nine neighbors,
consistent with the seven the predictor attends to (Section 3.2). Even
at 4 microns, counting neighbors that overlap the kept patches rather
than those whose centers fall inside gives a median of 4, so the
cell-only embedding does not exclude every neighbor and the drops we
report are, if anything, underestimates of what the surroundings
contribute. We did not go below 4 microns. The pooling region is the
convex hull of the segmented nucleus, so the band between the hull and 4
microns is largely the cell's own cytoplasm; removing it would discard
information about the cell itself and leave the encoder even fewer
tokens, so a further drop could not be attributed to context. The
recovery with radius also reflects the encoder seeing more of its input,
so the ladder bounds rather than separates the role of the neighbors.

Three cautions apply. Masking about 90 percent of the tokens is far from
what the encoder saw in training, which is why we report a ladder of
radii rather than one setting; the effect shrinks monotonically as more
surroundings are kept. Slide identity is also harder to read from the
cell-only embedding (12-way accuracy 0.885 against 0.982 for \(m\)), and
adding \(\mu\) restores it (0.987), so part of the typing drop and its
recovery may be slide-level staining signal rather than context; the
neighbor probe is scored within each held-out slide. The effects are
small, at most 0.03 macro-F1, and the one fold in which the cell-only
embedding types better is the slide on which \(m\) types worst.

\section{How much context the predictor needs}
\label{app:context}

Since the attention analysis says about seven of 36 neighbors are used,
we retrained with \(K_c=12\). This was a pre-registered non-inferiority
test with two primary endpoints fixed before the run: held-out
validation loss against a margin of twice the control seed standard
deviation, and typing against a margin of 0.005 macro-F1. A separate arm
replaced the fixed neighbor count with a fixed \(22\,\mu\mathrm{m}\)
radius.

\begin{table}[h]
\centering
\small
\begin{tabular}{lrrl}
\toprule
arm & $\Delta$ validation loss & $\Delta$ typing & verdict \\
\midrule
$K_c=12$                  & $+3.3$ (margin 8.108) & $-0.0008$ & loss non-inferior; typing inconclusive \\
$22\,\mu\mathrm{m}$ radius & $\mathbf{+401.6}$     & $+0.0004$ & loss fails; typing non-inferior \\
\bottomrule
\end{tabular}
\end{table}

Source: \texttt{20260818\_t2b\_depth\_screen} (margin rule),
\texttt{20260820\_t2\_k12\_cap22\_typing} (typing and the margin value)
and \texttt{20261106\_t2\_release\_supplement/val\_nll\_k12\_cap22.tsv}
(validation loss, the mean of the last three epochs on which the margin
was defined).

The \(K_c=12\) typing result is not certified: its 90 percent lower
bound, \(-0.0058\), falls below the \(-0.005\) margin, and with a
minimum detectable effect of 0.0085 the design had little power to show
non-inferiority at that margin. And the radius arm is far worse on the
objective it was trained on (about 400 units of held-out negative
log-likelihood, because a 22 micron radius keeps a median of only 12 of
the 36 neighbors) while typing indistinguishably. A predictor can be
substantially worse at its own training objective and score the same on
the downstream readout, which is a caution about using validation loss
to select representations.

\section{Per-class and per-composition comparison of the two representations}
\label{app:perclass}

This is the per-class measurement behind the pooled logistic comparison
of Section 3.1. Same 12 leave-one-patient-out folds, same predictor as
Table~\ref{tab:typing}, logistic readout, \(C=0.01\) fixed, per-class F1
as written by the readout; \(\Delta = \mu - m\) paired per fold. MDE80
is the smallest true effect this paired design detects 80\% of the time,
\((t_{0.975,n-1}+t_{0.8,n-1})\,s/\sqrt{n}\) for \(n\) paired folds with
standard deviation \(s\), as throughout the appendix; the macro-F1 row
reproduces the logistic/pca0 column of Table~\ref{tab:typing} exactly,
which is the consistency check that these are the same folds.

\begin{table}[h]
\centering
\small
\caption{Pooled per-class comparison of the two representations, and the slide-composition split.
Same 12 folds and readout as Table \ref{tab:typing}; $\Delta = \mu - m$ paired per fold.}
\label{tab:perclass}
\begin{tabular}{llrrrrrr}
\toprule
slides & metric & $m$ & $\mu$ & $\Delta$ & folds $\mu>m$ & $p$ & MDE80 \\
\midrule
all (12) & macro-F1 & 0.6159 & 0.6191 & $+0.0032$ & 8/12 & 0.129 & 0.0052 \\
         & immune   & 0.5255 & 0.5263 & $+0.0008$ & 7/12 & 0.380 & 0.0082 \\
         & stromal  & 0.6645 & 0.6679 & $+0.0034$ & 10/12 & 0.151 & 0.0086 \\
         & tumor    & 0.6578 & 0.6632 & $+0.0054$ & 8/12 & 0.034 & 0.0066 \\
\midrule
stroma-dominant (6) & stromal & 0.7518 & 0.7567 & $+0.0049$ & 6/6 & 0.031 & 0.0083 \\
                    & tumor   & 0.5714 & 0.5796 & $+0.0082$ & 5/6 & 0.063 & 0.0102 \\
tumor-dominant (6)  & stromal & 0.5772 & 0.5790 & $+0.0018$ & 4/6 & 0.844 & 0.0183 \\
                    & tumor   & 0.7442 & 0.7468 & $+0.0026$ & 3/6 & 0.563 & 0.0102 \\
\bottomrule
\end{tabular}
\end{table}

Source:
\texttt{20260824\_015328\_t2\_perclass\_strata\_d2perel/per\_class\_and\_strata.tsv};
its \texttt{mde80} column uses the normal approximation
\(2.80\,s/\sqrt{n}\), which the table converts to the \(t\) form.

This is a null, not a trend. \(\mu\) is nominally ahead on all three
classes, and the largest effect (tumor, \(+0.0054\), \(p=0.034\)) still
sits \emph{below} the effect the design can detect (\(0.0066\)), so a
nominal \(p<0.05\) here does not license a claim; with three classes and
no multiplicity correction it is weaker still. The stratified rows are
weaker again: six folds per stratum puts the two-sided Wilcoxon floor at
\(p=0.031\), so the one row attaining it is unanimous rather than
powered. And the \emph{continuous} form of the same test does not
corroborate the binned one: the Spearman correlation between a slide's
\(\Delta\) and its tumor fraction is \(-0.14\) for macro-F1, \(-0.39\)
for the tumor class and \(+0.27\) for immune, with no consistent sign.
We report the split because we ran it, and we decline to interpret it.

The stratifier is the slide's own label composition, independent of both
arms and of any prediction, so it cannot leak; it is tabulated in
Appendix~\ref{app:composition}.

\section{What the predictor attends to}
\label{app:attention}

The full attention profile behind Section~3.2. The quantities quoted
there are the effective context, the top-6 mass, the rank of the
most-attended neighbor and the attention-weighted distance; the rest are
given for completeness.

\begin{table}[h]
\centering
\small
\caption{Layer-0 cross-attention over the $K_c=36$ context
cells, 4 slides spanning a $2.8\times$ range in segmented-cell count ($4.5\times$ in labeled cells, Appendix \ref{app:composition}), 4,096 cells each. Effective $K$ is $\exp$
of the attention entropy, a tail-generous soft count that if anything over-states how many cells are
used; the top-$k$ masses are assumption-free and agree.}
\label{tab:attention}
\begin{tabular}{lr}
\toprule
quantity & value \\
\midrule
effective $K = \exp(H)$ of 36 given & \textbf{7.35} \\
\quad per-slide range & 7.11 -- 7.64 \\
attention mass, top-1 neighbor & 0.478 \\
\quad top-3 & 0.742 \\
\quad top-6 & \textbf{0.859} \\
\quad top-12 & 0.940 \\
most-attended neighbor is among the 8 nearest & 0.951 \\
attention-weighted mean distance & $13.62\,\mu\mathrm{m}$ \\
unweighted mean distance over 36 neighbors & $27.00\,\mu\mathrm{m}$ \\
crop half-width, for comparison & $28\,\mu\mathrm{m}$ \\
\bottomrule
\end{tabular}
\end{table}

Source: \texttt{20260820\_t2\_effective\_k/ctrl\_*/effective\_k.json}.

\section{Where the neighborhood helps: quintiles of morphological ambiguity}
\label{app:strata}

Where the neighborhood helps is not uniform across cells, and the pooled
comparison of Section~3.1 averages over it. Both readouts are given,
because they do not agree on the shape of the effect.

\begin{table}[h]
\centering
\small
\caption{Held-out cells binned by the $m$-only probe's decision margin, the probe fitted on the 11
\emph{training} slides and applied to held-out \emph{features}, so no held-out label selects cells.
q0 = morphology least decisive. $C=0.01$ fixed, \texttt{class\_weight=balanced}; 12 LOPO folds;
$\approx$2{,}400 cells per quintile per fold (about 2{,}000 for \emph{notNOS}). $\Delta = \mu - m$ paired per fold. \emph{notNOS} drops
cells whose marker assignment was ambiguous. The upper panel is the multinomial logistic readout
that Table \ref{tab:typing} leads with; the lower panel is the Nystroem RBF(1024) readout.
\emph{Two cautions.} $\Delta$ here is \textbf{post-hoc}: the pre-registered primary was
$m\oplus\mu$ vs $m$ (best $+0.0163$ under the Nystroem readout on notNOS cells and $+0.0101$ under the logistic readout, all below our $+0.02$ threshold). And the \textbf{monotone
progression is specific to the Nystroem readout}; on the primary readout only q0 exceeds its own MDE80
(0.0131 all labels, 0.0182 notNOS); q3 is nominally lower ($-0.0020$, $p = 0.027$) but below its
MDE80 of 0.0029.}
\label{tab:strata}
\begin{tabular}{lrrrr}
\toprule
quintile & $m$ & $\mu$ & $\Delta$ (folds) & $\Delta$ notNOS (folds) \\
\midrule
\multicolumn{5}{l}{\emph{multinomial logistic, the primary readout}} \\
q0 least decisive & 0.4385 & 0.4552 & $\mathbf{+0.0167}$ (11/12) & $\mathbf{+0.0251}$ (11/12) \\
q1 & 0.5355 & 0.5362 & $+0.0008$ (6/12) & $-0.0028$ (4/12) \\
q2 & 0.6302 & 0.6277 & $-0.0025$ (4/12) & $-0.0019$ (6/12) \\
q3 & 0.6816 & 0.6796 & $-0.0020$ (2/12) & $-0.0019$ (1/12) \\
q4 most decisive & 0.7573 & 0.7569 & $-0.0004$ (0/12) & $-0.0004$ (2/12) \\
\midrule
\multicolumn{5}{l}{\emph{Nystroem RBF(1024) then logistic}} \\
q0 least decisive & 0.4435 & 0.4623 & $\mathbf{+0.0188}$ (12/12) & $\mathbf{+0.0252}$ (12/12) \\
q1 & 0.5254 & 0.5381 & $+0.0126$ (12/12) & $+0.0191$ (12/12) \\
q2 & 0.6218 & 0.6284 & $+0.0067$ (9/12) & $+0.0109$ (10/12) \\
q3 & 0.6761 & 0.6795 & $+0.0034$ (10/12) & $+0.0050$ (9/12) \\
q4 most decisive & 0.7570 & 0.7580 & $+0.0011$ (6/12) & $+0.0027$ (6/12) \\
\bottomrule
\end{tabular}
\end{table}

Source: \texttt{20260818\_180729\_t2\_positive\_control\_margin} and
\texttt{20260818\_195021\_t2\_positive\_control\_margin\_nystroem}.

The quintiles are cut on a quantity derived from one of the two arms
being compared, so the bins are not equally hard by construction and q0
is where \(m\) sits nearest its own worst case. What the table supports
is that the neighborhood is worth most where the cell's own appearance
is least decisive, not that \(\mu\) is the better representation.

\section{Values quoted in Sections 3 and 4 without a table of their own}
\label{app:values}

\paragraph{The training-free neighbor average.}

Pooled over all held-out cells, same 12 folds, same cells and seed as
Table~\ref{tab:typing}, \(C=0.01\) fixed. \emph{nbr} is the arithmetic
mean of the 36 nearest neighbors' frozen embeddings, taken over all
segmented cells rather than the labeled subset, so it reads the same
population the predictor's context does.

\begin{table}[h]
\centering
\small
\begin{tabular}{lrrrrrrr}
\toprule
readout & $m$ & $\mu$ & \emph{nbr} & contrast & $\Delta$ & folds & MDE80 \\
\midrule
logistic/pca0 & 0.6159 & 0.6191 & 0.6063 & $\mu-$\emph{nbr} & $+0.0128$ & 9/12 & 0.0139 \\
              &        &        &        & \emph{nbr}$-m$   & $-0.0097$ & 4/12 & 0.0158 \\
\midrule
nystroem/pca0 & 0.6174 & 0.6242 & 0.6049 & $\mu-$\emph{nbr} & $+0.0193$ & 9/12 & 0.0246 \\
              &        &        &        & \emph{nbr}$-m$   & $-0.0125$ & 3/12 & 0.0296 \\
\bottomrule
\end{tabular}
\end{table}

No contrast exceeds its MDE80: the logistic \(\mu-\)\emph{nbr} contrast
falls short by 0.0011, and the nystroem one, though larger, sits below
its MDE80 of 0.0246, so both are underpowered positives. Both
\emph{nbr}\(-m\) contrasts are below their MDE80 as well, which is why
Section~3.1 reports the average as nominally below the cell's own
embedding rather than as significantly worse.

\paragraph{Geometry of $\mu$ against $m$.}

At the \(56\,\mu\mathrm{m}\) crop, 12 slides, 30,000 cells each.
Cosines, mean squared errors and the calibration ratio are medians over
slides; the two \(R^2\) values are pooled over all 360,000 cells. Cosine
is uncentered, then recomputed after removing each slide's mean of
\(m\). Mean squared error is per slide, against two baselines: a
per-slide constant, and the arithmetic mean of the same 36 neighbors.

\begin{table}[h]
\centering
\small
\begin{tabular}{lrlr}
\toprule
quantity & value & quantity & value \\
\midrule
$\cos(\mu, m)$ uncentered & 0.8085 & MSE, per-slide constant & 0.2981 \\
$\cos(\mu, m)$ slide-centered & 0.7337 & MSE, 36-neighbor mean & 0.2440 \\
$R^2$ total & 0.5322 & MSE, learned predictor & 0.1347 \\
$R^2$ within slide & 0.5107 & calibration $E[r^2]/E[\sigma^2]$ & 0.9175 \\
\bottomrule
\end{tabular}
\end{table}

\paragraph{Arms at the $56\,\mu\mathrm{m}$ crop.}

Macro-F1, 12 folds, logistic probe at \(C=0.01\), all arms scoring
identical cells. \(m - \mu\) is the residual.

\begin{table}[h]
\centering
\small
\begin{tabular}{lrrrrrr}
\toprule
$m$ & $\mu$ & $m \oplus \mu$ & $m \oplus$ \emph{nbr} & \emph{nbr} & $m-\mu$ & $m \oplus (m-\mu)$ \\
\midrule
0.6159 & 0.6191 & 0.6143 & 0.6141 & 0.6063 & 0.5490 & 0.6143 \\
\bottomrule
\end{tabular}
\end{table}

The \emph{nbr} entry here comes from a different run than the table
above and reproduces it to four decimals, which is the only cross-run
agreement we have on that arm.

\paragraph{The label ceiling.}

Replacing the patient-held-out split with a random 30 percent split in
an earlier configuration of the same benchmark, whose patient-held-out
\(m\) is 0.5963 with the linear readout, raises macro-F1 on \(m\) to
0.7113 with a linear readout, 0.7028 to 0.7172 across four readouts and
0.6860 with a small MLP; Section~4 quotes about 0.71. Train and test
cells then come from the same patients, so this bounds the label ceiling
from below and is not an attainable cross-patient target. It rests on
two draws.

Sources, in order:
\texttt{20260826\_131135\_t2\_nbr\_smoother\_\{logistic,nystroem\}},
\texttt{20260824\_021937\_t2\_mu\_m\_geometry\_sigma\_spec},
\texttt{20260819\_t2\_selftile56\_typing/ctrl\_logistic\_pca0},
\texttt{20260816\_163104\_t2\_random30\_vs\_lopo\_nonlinear}.

\section{Neighborhood homogeneity: strata, per-class detail, and replication}
\label{app:homogeneity}

\begin{table}[h]
\centering
\small
\caption{Cells grouped by the fraction of their 8 nearest neighbors sharing the target's reference
type. Macro-F1, $\Delta = \mu - m$ paired over the same 12 leave-one-patient-out folds, Nystroem
readout, $C=0.01$ fixed. MDE80 is the smallest effect this design detects 80\% of the time.
$\sigma$ is the root mean square of the predictor's per-dimension predicted standard deviations,
$\sqrt{\frac{1}{D}\sum_d \sigma_d^2}$ over the $D$ embedding dimensions, averaged over the cells in
the stratum. Cells/fold is the median over the 12 folds.
\emph{Diagnostic}: the stratifier reads held-out labels.}
\label{tab:homogeneity}
\begin{tabular}{lrrrrrrr}
\toprule
neighborhood & cells/fold & $m$ & $\mu$ & $\Delta$ & folds $\mu>m$ & MDE80 & $\sigma$ \\
\midrule
unmatched            & 489     & 0.1701 & 0.1509 & $\mathbf{-0.0192}$ & 0/12  & 0.0119 & 0.4026 \\
mixed                & 8{,}322 & 0.5732 & 0.5804 & $+0.0072$          & 10/12 & 0.0063 & 0.3951 \\
homogeneous          & 3{,}151 & 0.8055 & 0.8320 & $\mathbf{+0.0265}$ & 11/12 & 0.0151 & 0.3775 \\
\bottomrule
\end{tabular}
\end{table}

Source:
\texttt{20260825\_120048\_t2\_nbr\_homogeneity\_nystroem/contrasts.tsv};
per-class detail and the \(\sigma\) pairing from \texttt{per\_fold.tsv}
in the same directory; the logistic readout from
\texttt{20260826\_131135\_t2\_nbr\_smoother\_logistic/per\_fold.tsv}.

The three strata above are the extremes and the middle of a finer
ladder. Taking the own-type fraction at all nine of the values it can
hold over eight neighbors, \(\Delta\) rises monotonically apart from one
dip of \(10^{-5}\) and crosses zero between two neighbors sharing the
target's type (\(-0.0132\)) and three (\(+0.0017\)) on this readout.

\paragraph{The logistic readout.}

The table above uses the Nystroem readout. Under the multinomial
logistic readout that Table \ref{tab:main} leads with, on the same cells
and folds, only the unmatched stratum separates: \(\Delta = -0.0205\),
with \(\mu\) ahead in 1 of 12 folds, against an MDE80 of 0.0152. The
mixed stratum gives \(+0.0038\) (9 of 12, MDE80 0.0050) and the
homogeneous stratum \(+0.0061\) (9 of 12, MDE80 0.0192), both below what
the design detects. The finer ladder crosses zero between four of eight
neighbors sharing the type (\(-0.0024\)) and five (\(+0.0064\)) and is
not monotone, falling from \(+0.0142\) at seven of eight to \(+0.0061\)
at eight. The loss where a cell is a local exception holds under both
readouts; the gain in uniform tissue is detectable only under the
nonlinear one.

The \(\sigma\) column is paired as well: the difference between the
unmatched and homogeneous strata is \(+0.0251\) in 10 of 12 folds, and
\(\sigma\) orders the three strata monotonically in 10 of 12. It
replicates at 36 neighbors, \(+0.0241\), higher in 7 of the 8 folds
whose held-out slide has any unmatched cell at that size. \(\sigma\) is
also calibrated, the ratio of realized squared error to predicted
variance being 0.917, which is what licenses reading it as an error
estimate at all. We claim no more from it than the separation of these
strata. Across the full range \(\sigma\) tracks neighbor-type entropy at
a rank correlation of only 0.106 with inconsistent sign across slides,
and tracks the embedding norm more strongly at 0.341, so it is not a
clean measure of niche mixing. These two correlations use the mean of
the per-dimension standard deviations rather than the root mean variance
used above.

Detail behind Table~\ref{tab:homogeneity}. Same 12 leave-one-patient-out
folds, 12,000 cells per slide, Nystroem readout with \(C=0.01\) fixed.
Per-class recall and precision are reported rather than macro-F1, which
is undefined within a single class; cells/fold is the median over the 12
folds, so per-class rows need not sum to the stratum; and both are given
because a recall gain alone can mean only that an arm calls that class
more often. They move together except in three entries with changes of
opposite sign (tumor in the unmatched stratum, stromal and tumor in the
mixed one).

\begin{table}[h]
\centering
\small
\begin{tabular}{llrrrrr}
\toprule
neighborhood & class & cells/fold & recall $m$ & recall $\mu$ & $\Delta$ recall (folds) & $\Delta$ precision (folds) \\
\midrule
unmatched     & Immune  & 248 & 0.2402 & 0.2197 & $-0.0205$ (3/12) & $-0.0215$ (3/12) \\
              & Stromal & 134 & 0.2120 & 0.1703 & $\mathbf{-0.0418}$ (0/12) & $\mathbf{-0.0300}$ (0/12) \\
              & Tumor   & 108 & 0.0978 & 0.0998 & $+0.0021$ (4/12) & $-0.0079$ (5/12) \\
\midrule
mixed         & Immune  & 1{,}560 & 0.6083 & 0.6124 & $+0.0041$ (6/12) & $+0.0130$ (10/12) \\
              & Stromal & 3{,}534 & 0.6020 & 0.5980 & $-0.0040$ (5/12) & $+0.0154$ (11/12) \\
              & Tumor   & 2{,}930 & 0.5468 & 0.5671 & $+0.0204$ (10/12) & $-0.0011$ (5/12) \\
\midrule
homogeneous   & Immune  & 358 & 0.8970 & 0.9124 & $+0.0154$ (10/12) & $+0.0380$ (10/12) \\
              & Stromal & 1{,}020 & 0.8844 & 0.8900 & $+0.0056$ (10/12) & $+0.0481$ (11/12) \\
              & Tumor   & 976 & 0.8546 & 0.8750 & $+0.0204$ (11/12) & $+0.0037$ (9/12) \\
\bottomrule
\end{tabular}
\end{table}

We report fold counts rather than \(p\) values here. At 12 folds with
ties present, the paired signed-rank test falls back on a normal
approximation that its own implementation warns is unreliable at this
sample size, and no correction is applied across the 3 classes
\(\times\) 3 strata \(\times\) 2 metrics. The unanimous entry, stromal
precision lower in 12 of 12 in the unmatched stratum, and the
near-unanimous ones, stromal recall there (lower in 11, tied in 1) and
11/12 for tumor recall and stromal precision in the homogeneous one and
for stromal precision in the mixed one, are the claims that do not
depend on that choice.

\paragraph{Replication at 36 neighbors.}

The ordering is unchanged. The homogeneous stratum gives \(+0.0466\) in
12 of 12 folds against an MDE80 of \(0.0413\), and the mixed stratum
\(+0.0068\) in 11 of 12. The unmatched stratum at \(k=36\) is
\emph{underpowered} and we do not read it: 75 cells per fold,
\(\Delta = -0.0205\) against an MDE80 of \(0.0268\).

\section{Slide composition}
\label{app:composition}

The stratifier used in Table~\ref{tab:perclass}, computed from the
reference labels over all labeled cells in each slide, independent of
any prediction. Fractions are of all labeled cells, so rows need not sum
to one. The split is at the median tumor fraction.

\begin{table}[h]
\centering
\small
\begin{tabular}{lrrrrl}
\toprule
slide & labeled cells & immune & stromal & tumor & stratum \\
\midrule
Slide 1  & 352{,}991 & 0.170 & 0.108 & 0.722 & tumor-dominant \\
Slide 2  & 83{,}534  & 0.104 & 0.319 & 0.577 & tumor-dominant \\
Slide 3  & 181{,}080 & 0.129 & 0.300 & 0.515 & tumor-dominant \\
Slide 4  & 378{,}995 & 0.402 & 0.068 & 0.470 & tumor-dominant \\
Slide 5  & 259{,}861 & 0.103 & 0.457 & 0.441 & tumor-dominant \\
Slide 6  & 153{,}774 & 0.107 & 0.452 & 0.356 & tumor-dominant \\
Slide 7  & 174{,}060 & 0.213 & 0.270 & 0.260 & stroma-dominant \\
Slide 8  & 275{,}624 & 0.342 & 0.424 & 0.206 & stroma-dominant \\
Slide 9  & 245{,}649 & 0.172 & 0.450 & 0.185 & stroma-dominant \\
Slide 10 & 133{,}101 & 0.187 & 0.580 & 0.182 & stroma-dominant \\
Slide 11 & 265{,}407 & 0.286 & 0.487 & 0.172 & stroma-dominant \\
Slide 12 & 169{,}294 & 0.177 & 0.686 & 0.131 & stroma-dominant \\
\bottomrule
\end{tabular}
\end{table}

Source:
\texttt{20260824\_015328\_t2\_perclass\_strata\_d2perel/slide\_composition.tsv}.

Composition is computed over all labeled cells, whereas the probe
samples 12,000 per slide; we do not assume the two are identical. Note
also that ``tumor-dominant'' here is only a split at the median, not a
claim that these six slides are tumor-rich in absolute terms; the median
tumor fraction is 0.31, and Slide 6 sits on the tumor side at a tumor
fraction of 0.356. Slides are numbered here in order of decreasing tumor
fraction and carry no other meaning.

\end{document}